\documentclass[10pt,twocolumn,letterpaper]{article}

\usepackage[pagenumbers]{cvpr} 
\usepackage{colortbl}

\definecolor{cvprblue}{rgb}{0.21,0.49,0.74}
\usepackage[pagebackref,breaklinks,colorlinks,allcolors=cvprblue]{hyperref}
\usepackage{cuted}
\usepackage{caption}

\title{Physics-based Reconstruction of Hand-Object Interaction}

\author{
    Jiaheng Han \qquad
    Wei-Cheng Huang \qquad
    Shaoxiong Yao \qquad
    Kris Hauser \\[0.3em]
    University of Illinois Urbana-Champaign \\
    {\small\ttfamily
    \{jh127, wch7, syao16, kkhauser\}@illinois.edu}
}

\begin{document}
\maketitle

\begin{strip}
  \centering
  \includegraphics[width=\textwidth]{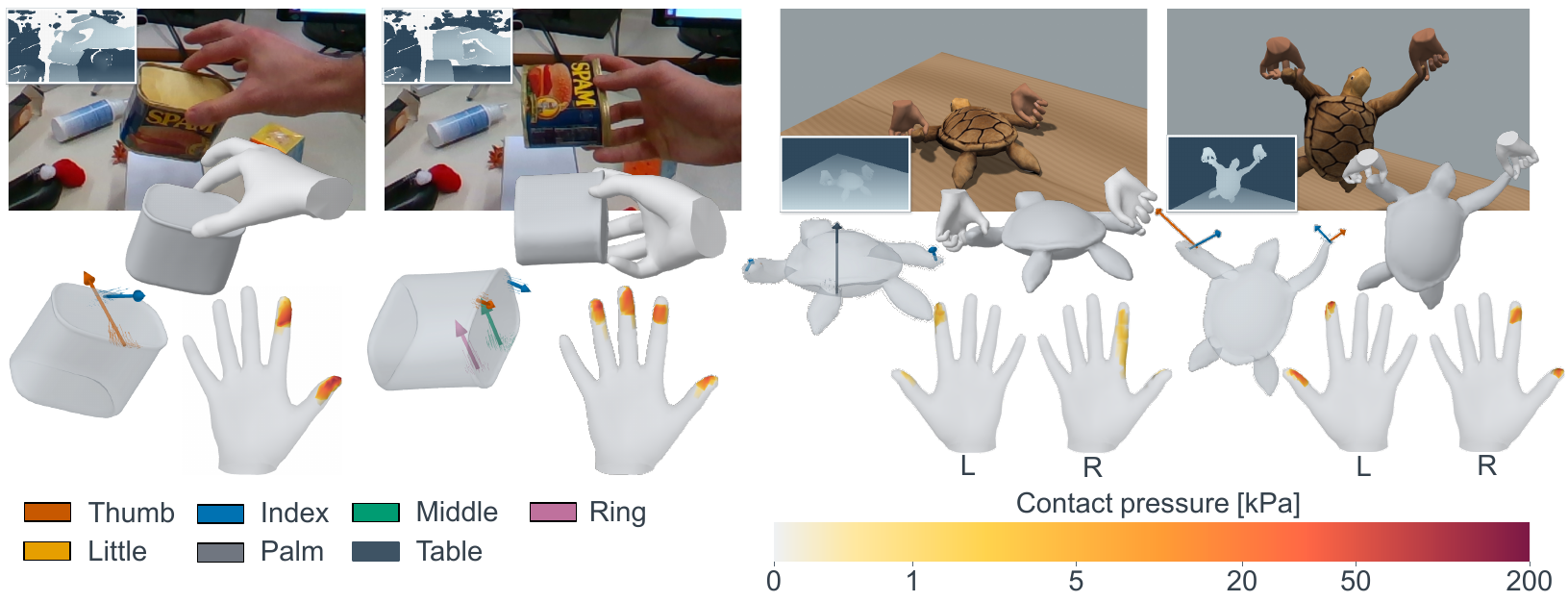}
  \captionsetup{hypcap=false}
  \captionof{figure}{PB-HOI estimates hand pose, object shape, deformation and dense contact force from 4D hand-object interaction (HOI) video. Here the dense forces are aggregated for each part of the hand for visualization.}
  \label{fig:teaser}
  \captionsetup{hypcap=true}
\end{strip}

\begin{abstract}
High-fidelity reconstruction of hand-object interactions (HOI) from video is useful in many applications including robot policy learning, task understanding, and dataset annotation. Existing vision-based reconstruction methods generate non-physical artifacts including interpenetration, contact sliding, and phantom forces.  This paper presents PB-HOI, a physics-based optimization approach to regularize vision-based HOI reconstruction, which jointly estimates 3D hand pose, object geometry, and contact forces. The key insight is that appearance, geometry, and forces constrain one another: geometry determines where contact can occur, while physics constrains the forces that explain observed motion and deformation. The proposed method jointly optimizes for rendering loss, penetration, deformation energy, force balance, and force validity terms. Experimental results show that our approach reconstructs HOI more accurately than state-of-the-art vision-based methods in tracking rigid and deformable objects from RGB-D videos. PB-HOI also reduces artifacts found in ``ground truth'' annotations in the widely used DexYCB HOI dataset.
Project webpage: {\href{https://hjh371.github.io/PB-HOI/}{\color{cyan}https://hjh371.github.io/PB-HOI/}}.
\end{abstract}

\section{Introduction}

Understanding how humans interact with their surroundings is a core problem in computer vision, and hand-object interaction (HOI) is prevalent across most human activities. Reconstructing HOI is a widely studied vision task, with a multitude of applications such as task understanding, training systems, and proficiency measurement in XR devices and smart glasses, as well as robotics applications such as teleoperation, retargeting, and policy training. A key challenge for vision is the occlusion of fingers and other parts of the hand that arise when manipulating objects.  This even poses a problem for dataset annotation, since motion capture and multi-camera capture cannot always fully eliminate occlusions. As a result, existing vision-based methods often fail to accurately predict finger motion, with errors ranging around several millimeters ~\cite{chao2021dexycb,hampali2021ho3dv3}. In 3D HOI reconstructions, such errors can cause the fingers to either float away from the object, interpenetrate, or slide along the object surface, and these non-physical artifacts can cause problems for downstream applications. 

We present PB-HOI, a physics-based HOI approach that incorporates physical understanding of contact and deformation into the estimation process.  It refines vision-based tracking and 3D shape estimation using a novel postprocessing step that jointly optimizes for appearance, geometry, and physical consistency.  The optimization takes place over the entire trajectory of hand poses, object shape and poses, and contact forces across the object surface. For deformable objects, we also optimize the object's 3D deformation.  Loss terms include rendering loss, penetration loss, contact force validity, complementarity, force / moment balance, and deformation energy. The terms of loss in physics depend on a handful of assumed object parameters, including mass distribution, friction coefficient, whether the object is deformable or rigid, and, if deformable, the Lam\'{e} parameters. These are estimated from the input video using a VLM, and the method is relatively robust to parameter estimation errors.  

Applied to a variety of rigid tracking datasets, we show that PB-HOI outperforms state-of-the-art tracking methods in hand pose estimation accuracy, hand-object penetration, and object stability metrics. 

Qualitatively, we find that PB-HOI can also faithfully reconstruct deformable object manipulation. Moreover, the deformation energy loss reduces artifacts compared to assuming that the object is rigid. 

Surprisingly, we find noticeable penetration, sliding, and floating artifacts in the ``ground truth'' annotations in the DexYCB dataset, and the tracking results produced by our method produced qualitatively fewer artifacts and higher accuracy reconstruction. 

\begin{figure*}[t]
  \centering
  \includegraphics[width=\textwidth]{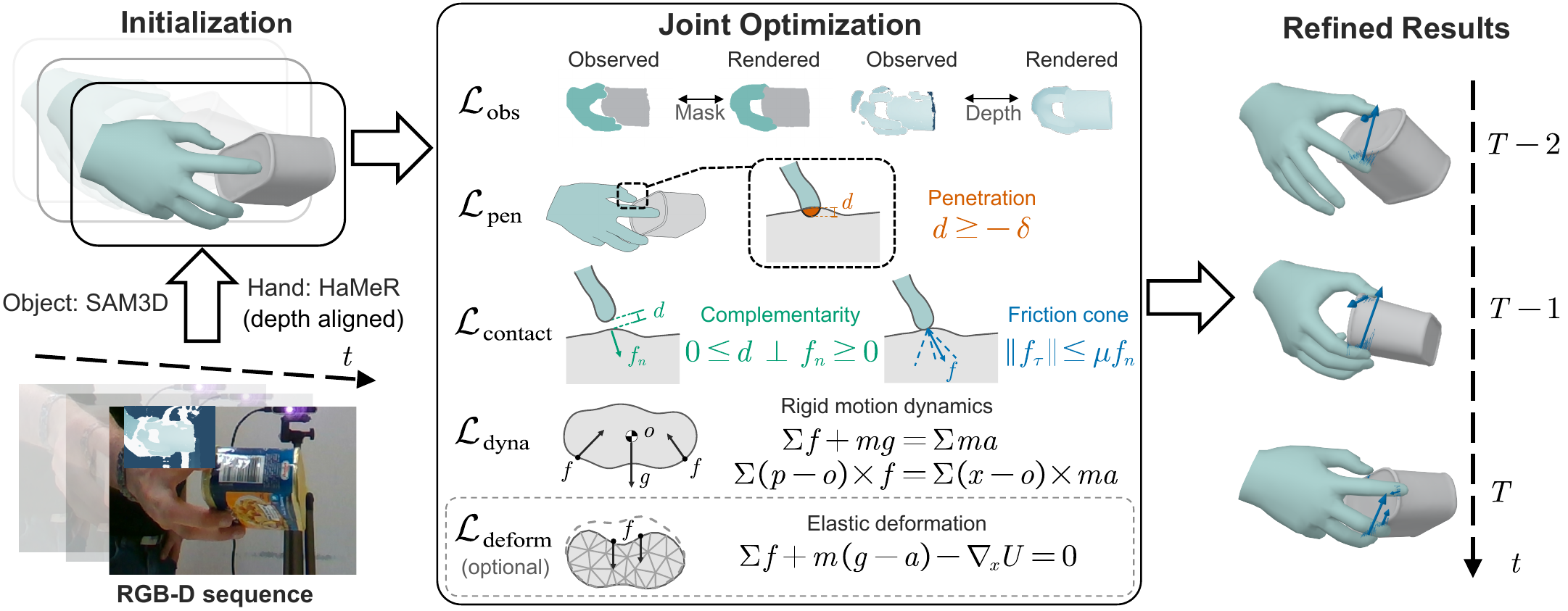}
  \caption{Overview of PB-HOI. Starting from visual hand and object estimates, we jointly refine geometry, motion, and contact forces using rendering and physics constraints. For deformable objects, an additional loss penalizes violations of local elastic force balance.}
  \label{fig:pipeline}
\end{figure*}

\section{Related Work}
\paragraph{Visual hand and object reconstruction.}
Visual models provide strong priors for reconstructing hands and objects from images.
Hand reconstruction methods recover articulated meshes from images~\cite{park2022handoccnet,pavlakos2024hamer,dong2024hamba,potamias2025wilor}, while object models such as SAM~3D reconstruct geometry from a single image~\cite{hong2024lrm,xu2024instantmesh,xiang2025trellis,sam3d2025}.
For videos, Dyn-HaMR~\cite{yu2025dynhamr} combines camera-motion recovery and interacting-hand motion priors to improve temporal consistency.
These methods provide detailed estimates of individual hands or objects, but leave hand--object contact and physical interaction unresolved.
We use HaMeR and SAM~3D as a starting point, then jointly refine their reconstructions using RGB-D observations and physical constraints.

\paragraph{Joint reconstruction and contact refinement.}
Joint hand--object reconstruction uses interaction cues to resolve occlusion and relative-placement ambiguities.
Several methods optimize hand--object reconstructions using image evidence and contact constraints derived from surface proximity, predefined hand regions, or occlusion and visibility cues~\cite{fan2024hold,aboukhadra2026ghost,wang2025magichoi,liu2025easyhoi,xu2026openchoir}.
Other methods learn which surface regions should touch or which points should correspond, then fit poses to these predictions~\cite{grady2021contactopt,yang2021cpf,zhou2022toch}.
Generative models also guide reconstruction.
G-HOP~\cite{ye2024ghop} uses a diffusion model of joint hand--object geometry to guide reconstruction toward plausible interactions, while 4D-HOF~\cite{li2026fourdhof} uses a generative model to refine initialized hand and object poses with image and contact guidance.
These methods improve geometric alignment and contact, but their reconstruction objectives do not require contact forces to explain the observed object motion.

\paragraph{Physics-based interaction reconstruction.}
Physics-based methods use force and object dynamics to improve hand--object interaction estimation.
Physical Interaction~\cite{hu2022physical} restricts candidate contacts to the fingertips and uses force balance to refine their contact states. Inverse kinematics then updates the hand pose to match the refined fingertip positions.
Physics-aware denoising~\cite{luo2024physics} considers forces distributed over object-surface samples, but assumes accurate object trajectories when refining the hand.
Both hold the reconstructed object geometry and trajectory fixed while correcting the hand.
DynamicHOI~\cite{guo2026dynamichoi} uses coupled hand and rigid-object dynamics to supervise trajectory prediction, while HOIC~\cite{hu2024hoic} learns a simulation controller to refine both hand and object motion.
PB-HOI instead jointly estimates hand pose, object geometry and motion, and contact forces using RGB-D observations and physical constraints. We use force balance and complementarity to optimize contact between the hand, object and environment without restricting it to predefined regions.

\paragraph{Deformable interaction reconstruction.}
Reconstructing deformable interactions requires explaining both contact and the resulting changes in object shape.
HMDO~\cite{xie2023hmdo} fits object deformation using multiview observations and contact derived from reconstructed hands, while ViTaM-D~\cite{yu2025vitamd} uses distributed tactile measurements to guide object reconstruction and refine hand poses.
PhysTwin~\cite{jiang2025phystwin} and PhysHanDI~\cite{lee2026physhandi} fit physical object models that reproduce observed deformation under hand motion.
PhysHanDI also uses simulated deformation to refine articulated hand poses.
However, both drive the object through heuristically assigned virtual spring attachments that persist during a reconstruction rollout and can transmit unrealistic tensile forces from hand.
Our formulation instead uses deformation to constrain contact forces while allowing contacts to form and release as the hand moves.

\section{Method}

Given an RGB-D sequence, PB-HOI jointly reconstructs hand poses, object shape and motion, and contact forces.
We initialize the hands and objects visually (Sec.~\ref{sec:representation}) and fit them to the observed masks and depth (Sec.~\ref{sec:observations}).
We formulate contact constraints (Sec.~\ref{sec:mechanics}), then use object dynamics to enforce force-motion consistency for both rigid and deformable objects (Sec.~\ref{sec:force_motion}).
We jointly refine all estimates over the sequence (Sec.~\ref{sec:joint_refinement}).

\subsection{Scene Representation and Initialization}
\label{sec:representation}

At time $t\in\{1,\ldots,T\}$, the observations are an RGB image $I_t$, depth $D_t$, and instance masks $M_t$ for the hands and objects.
We represent each hand by its MANO articulation, wrist pose, and shape coefficients, and each object by a shared rest mesh together with its rigid pose or deformable vertex positions at each frame.
For simplicity, we describe one object below and omit its index.

\paragraph{Visual initialization.}
We reconstruct an initial object mesh with SAM3D~\cite{sam3d2025} and initialize the object poses with FoundationPose~\cite{wen2024foundationpose}.
For each hand, we initialize the MANO~\cite{romero2017mano} parameters with HaMeR~\cite{pavlakos2024hamer} and keep the estimated shape coefficients $\beta_t$ fixed during optimization.
To align each hand with the observed depth, we translate its wrist along the camera ray based on the difference between the rendered and observed hand depths.
If the object rests on a table, we model the tabletop by fitting a plane to the background point cloud.
Given an RGB frame and the object's bounding box, we prompt a VLM (gpt-6-astra)~\cite{openai2026gpt6astra} to predict the object's mass and coefficient of friction.
For deformable objects, we also ask the VLM to predict the elastic parameters.

\paragraph{Object geometry.}

To correct errors in the SAM3D reconstruction, we refine its rest geometry using a smooth displacement field controlled by a set of control points shared across the sequence~\cite{sederberg1986ffd}.
Let $\bar{X}_i$ be a vertex of the initialized mesh and $c=\{c_k\}$ be the control-point displacements.
The corrected vertex is
\begin{equation}
  X_i(c)=\bar{X}_i+\sum_k B_k(\bar{X}_i)c_k,
  \label{eq:rest_shape}
\end{equation}
where $c_k\in\mathbb{R}^3$ are bounded displacements and $B_k$ are cubic tensor-product Bernstein weights centered over the reference vertices.
This gives a zero-mean displacement field, separating shape correction from rigid translation.
For a rigid object, let $x_{ti}=R_tX_i(c)+p_t$ be the vertex position in the world frame, where $R_t$ and $p_t$ are its rotation and translation at frame $t$.
For a deformable object, we tetrahedralize the mesh using TetGen~\cite{tetgen2015} and optimize its nodal positions $x_{ti}$ directly, using the corrected rest nodes $X_i(c)$ to compute elastic forces.
This allows the optimizer to correct initial reconstruction errors separately from per-frame deformation.

\subsection{Visual Supervision}
\label{sec:observations}

We render all hands and objects together using nvdiffrast~\cite{laine2020nvdiffrast}, producing visible instance masks $\hat{M}_t$ and depth $\hat{D}_t$.
The visual objective combines mask discrepancy $\ell_m$ and depth discrepancy $\ell_d$
\begin{equation}
  \mathcal{L}_{\mathrm{obs}}=\frac{1}{T}\sum_t
  \left[w_m\ell_m(\hat{M}_t,M_t)+w_d\ell_d(\hat{D}_t,D_t)\right].
  \label{eq:observation}
\end{equation}
The mask term uses an $L_1$ loss, ignoring environment occluded regions.
The depth term uses a Huber loss over valid overlapping depth pixels.

\subsection{Contact Constraints}
\label{sec:mechanics}

We model contact through physical constraints without assuming a specific contact map.
Hands, other objects, and the environment are candidate contact for each object.
For every candidate pair, we define a contact force at the center of each triangle in the object surface mesh.
Each candidate $j$ has a signed distance gap $d$, a unit normal $n$ pointing in the compressive direction onto the object, and an unknown force $f$. We decompose the contact force into normal and tangential components, $f_n=n^\top f$ and $f_\tau=f-f_nn$.

\paragraph{Penetration.}
Physically plausible contact should not involve deep interpenetration.
We therefore sample both surfaces of each hand--object and object--object pair to detect penetration.
We form $\mathcal{L}_{\mathrm{pen}}$ by penalizing samples more than $\delta=1\,\mathrm{mm}$ inside the opposing surface, independently of contact forces.
{
\begin{equation}
\mathcal{L}_{\mathrm{pen}}(d)=\max(-d-\delta,0).
  \label{eq:penetration}
\end{equation}
}
\paragraph{Contact feasibility.}
Penetration-free alone does not imply a feasible contact. A separated surface cannot exert force, and a touching surface can push but cannot pull, i.e. unilateral contact expressed by force distance complementarity. Moreover, for frictional contact with friction coefficient $\mu_f$, the Coulomb friction model requires the contact forces stay inside the friction cone
\begin{equation}
  d\geq0,\quad f_n\geq0,\quad df_n=0,\quad
  \|f_\tau\|\leq\mu_f f_n.
  \label{eq:contact_conditions}
\end{equation}
Therefore, we use the Fischer--Burmeister residual~\cite{macklin2019nonsmooth} to penalize the complementarity violation and we also penalize the excess frictional force outside the friction cone using the following loss
\begin{align}
  \phi(\bar{d},\bar{f}_n)
  &=\sqrt{\bar{d}^{\,2}+\bar{f}_n^{\,2}}-\bar{d}-\bar{f}_n,\\
  \psi(\bar{f}_\tau,\bar{f}_n)&=[\|\bar{f}_\tau\|-\mu_f[\bar{f}_n]_+]_+, \\
    \mathcal{L}_{\mathrm{contact}}
    &=\frac{1}{T}\sum_{t,j}(w_\phi\phi_{tj}^2+w_\psi\psi_{tj}^2).
  \label{eq:complementarity}
\end{align}
where $[u]_+=\max(u,0)$. Here we normalize the gap and force as $\bar{d}=d/d_c$ and $\bar{f}=f/f_c$ to make the contact penalty independent of the choice of physical units, where $d_c$ and $f_c$ are reference scales.

\subsection{Force Motion Constraints}
\label{sec:force_motion}
The contact constraints in Sec.~\ref{sec:mechanics} enforce local contact feasibility but do not guarantee consistency with the observed object motion. We therefore enforce global force and moment balance to account for the object's motion, together with local force balance to explain deformation in non-rigid objects. We first describe force and moment balance for rigid motion, then introduce local force balance for deformable objects.
\paragraph{Rigid Motion Dynamics.}

Let $m_i$, $x_{ti}$, and $a_{ti}$ denote the mass, position, and acceleration of node $i$.
We denote the object's total mass by $m=\sum_i m_i$, its center of mass by $o_t$, and gravity by $g$.

For contact forces $f_{tj}$ applied at $p_{tj}$, the residual force and moment are
\begin{equation}
\begin{aligned}
  r_t^F &= \sum_j f_{tj}+mg-\sum_i m_i a_{ti},\\
  r_t^\tau &= \sum_j(p_{tj}-o_t)\times f_{tj}
    -\sum_i(x_{ti}-o_t)\times m_i a_{ti}.
\end{aligned}
\label{eq:balance}
\end{equation}
We therefore enforce force motion consistency by penalizing their weighted squared norms
\begin{equation}
  \mathcal{L}_{\mathrm{dyna}}=\frac{1}{T}\sum_t
    \left(w_F\|r_t^F\|^2+w_\tau\|r_t^\tau\|^2\right).
  \label{eq:balance_loss}
\end{equation}
Here, the accelerations $a_{ti}$ are computed from
the reconstructed trajectories. The consideration of acceleration in force and moment balance extends beyond the static-equilibrium assumption related works adopted~\cite{zhao2022stability}. In addition, we enforce that the same force acts with opposite signs at a shared point of application in an object-object contact, preserving action--reaction force and moment balance, i.e. Newton's third law.

\begin{table*}[!t]
  \centering
  \color{black}
  \hypersetup{citecolor=black}
  \definecolor{rankfirst}{rgb}{1,0.6,0.6}
  \definecolor{ranksecond}{rgb}{1,0.8,0.6}
  \setlength{\fboxsep}{1pt}
  \footnotesize
  \renewcommand{\arraystretch}{1.2}
  \setlength{\tabcolsep}{2pt}
  \begin{tabular*}{\textwidth}{@{\extracolsep{\fill}}lcccccccc@{}}
    \toprule
    & \multicolumn{2}{c}{Hand} & \multicolumn{3}{c}{Object} & \multicolumn{2}{c}{Interaction} & Physics \\
    \cmidrule(lr){2-3}\cmidrule(lr){4-6}\cmidrule(lr){7-8}\cmidrule(lr){9-9}
    Method & absMPJPE [mm] $\downarrow$ & MPJPE [mm] $\downarrow$ & CD [cm] $\downarrow$ & F5 [\%] $\uparrow$ & F10 [\%] $\uparrow$ & CD$_h$ [cm] $\downarrow$ & Pen. [mm] $\downarrow$ & Stab. [\%] $\uparrow$ \\
    \midrule
    SAM3D + HaMeR & \cellcolor{ranksecond}18.68 & \cellcolor{ranksecond}4.01 & 0.76 & 76.78 & 95.37 & \cellcolor{ranksecond}2.07 & 8.01 & 9.18 \\
    ContactOpt~\cite{grady2021contactopt} & 29.40 & 16.40 & 0.76 & 76.78 & 95.37 & 2.68 & \cellcolor{ranksecond}5.97 & \cellcolor{ranksecond}45.46 \\
    MagicHOI~\cite{wang2025magichoi} & -- & 4.62 & 0.87 & 70.80 & 91.44 & 2.25 & 15.30 & 22.00 \\
    CHOIR~\cite{xu2026openchoir} & -- & 16.21/5.55$^{*}$ & 1.04/0.77$^{*}$ & 64.87/72.33$^{*}$ & 89.35/96.03$^{*}$ & 6.86/2.41$^{*}$ & 11.85 & 8.19 \\
    4D-HOF~\cite{li2026fourdhof} & -- & 4.60$^{*}$ & \cellcolor{rankfirst}0.24$^{*}$ & \cellcolor{rankfirst}90.24$^{*}$ & \cellcolor{ranksecond}98.13$^{*}$ & 2.17$^{*}$ & -- & -- \\
    \textbf{PB-HOI (Ours)} & \cellcolor{rankfirst}6.17 & \cellcolor{rankfirst}3.99 & \cellcolor{ranksecond}0.58 & \cellcolor{ranksecond}87.91 & \cellcolor{rankfirst}98.84 & \cellcolor{rankfirst}0.98 & \cellcolor{rankfirst}2.48 & \cellcolor{rankfirst}67.98 \\
    \midrule
    Ours w/o render & 22.17 & 4.02 & 0.66 & 83.74 & 98.10 & 2.22 & 2.25 & 62.94 \\
    Ours w/o penetration & 6.10 & 4.02 & 0.61 & 86.25 & 98.32 & 0.97 & 5.36 & 57.02 \\
    Ours w/o contact & 6.11 & 3.96 & 0.61 & 85.09 & 98.24 & 0.99 & 1.78 & 44.62 \\
    \bottomrule
  \end{tabular*}
  \caption{Quantitative results  of rigid hand object reconstruction on HO3D-v3 under MagicHOI's evaluation setting. $^{*}$ denotes published results. \colorbox{rankfirst}{best} and \colorbox{ranksecond}{second-best}.}
  \label{tab:ho3d_baselines}
\end{table*}

\paragraph{Accounting for Object Deformation.}

For a deformable object, global force and moment balance alone does not ensure that the applied forces explain its local deformation.
To relate these deformations to internal forces, we model the object as a three-dimensional elastic solid.
We compute the elastic forces at the mesh nodes using fixed-corotated elasticity~\cite{stomakhin2012energetically} and penalize the residual of Newton's second law at each node.

For tetrahedron $e$, let $D_{te}$ contain its current edge vectors and $D_e$ its corrected rest edge vectors obtained from $X(c)$.
The deformation gradient is $F_{te}=D_{te}D_e^{-1}$, with polar rotation $Q_{te}$ and rest volume $V_e$.
The VLM inferred Young's modulus and Poisson ratio determine the Lam\'e parameters $\mu$ and $\lambda$ in the elastic energy
\begin{equation}
  U_t=\sum_e V_e\left[
    \mu\|F_{te}-Q_{te}\|_F^2
    +\frac{\lambda}{2}(\det F_{te}-1)^2
  \right].
  \label{eq:elastic_energy}
\end{equation}
Let $f_{ti}$ denote the external contact forces distributed to node $i$, and $-\nabla_{x_{ti}}U_t$ denote the elastic force at that node.
Its force residual and the deform loss are
\begin{equation}
\begin{aligned}
  r_{ti}&=f_{ti}+m_i(g-a_{ti})-\nabla_{x_{ti}}U_t,\\
  \mathcal{L}_{\mathrm{deform}}
    &=\frac{1}{T}\sum_{t,i}\|r_{ti}\|^2.
\end{aligned}
  \label{eq:nodal_balance}
\end{equation}

\subsection{Joint Optimization}
\label{sec:joint_refinement}
In addition to the losses above, we regularize geometry, motion, and forces to reduce ambiguity and stabilize the joint optimization.
To regularize poorly observed regions, $\ell_{\mathrm{HaMeR}}$ penalizes squared changes in finger rotations and wrist orientation from initialization, while $\ell_{\mathrm{pose}}$ penalizes squared deviations from the initial rigid-object poses~\cite{xu2026openchoir}.
The shape regularization $\ell_{\mathrm{shape}}$ includes a squared $L_2$ penalty on mesh displacements to avoid unrealistic changes to the initial shape.
To improve temporal consistency and reduce jitter, $\ell_{\mathrm{temp}}$ penalizes squared accelerations of hand joints and object points.
Finally, since contact interaction do not uniquely determine the contact forces, we penalize squared force magnitudes $\ell_{\mathrm{force}}$ to discourage unnecessary loads.
These weighted terms form
\begin{equation}
  \mathcal{L}_{\mathrm{reg}}=\ell_{\mathrm{HaMeR}}+\ell_{\mathrm{pose}}+\ell_{\mathrm{shape}}+\ell_{\mathrm{temp}}+\ell_{\mathrm{force}}.
  \label{eq:regularization}
\end{equation}
Let $\Theta$ collect hand poses, object poses or nodal positions, shared shape controls, and contact forces.
We minimize
\begin{equation}
\begin{split}
  \mathcal{L}(\Theta)={}&\mathcal{L}_{\mathrm{obs}}
    +w_c\mathcal{L}_{\mathrm{contact}}
    +w_b\mathcal{L}_{\mathrm{dyna}}\\
    &+w_e\mathcal{L}_{\mathrm{deform}}
    +w_p\mathcal{L}_{\mathrm{pen}}
    +\mathcal{L}_{\mathrm{reg}}.
\end{split}
\label{eq:joint_objective}
\end{equation}
The deform term is omitted for rigid objects.
Following prior hand--object reconstruction methods~\cite{fan2024hold,xu2026openchoir}, we use a multi-stage optimization.
We first optimize the hand poses and object geometry using the rendering and penetration losses.
With geometry fixed, we initialize forces that explain the object motion and deformation. These stages provide a better contact initialization for subsequent joint refinement.

Finally, we jointly refine the hand poses, object geometry, and forces by minimizing the objective in Eq.~\eqref{eq:joint_objective} with the Adam optimizer~\cite{kingma2015iclr}.

\begingroup
\widowpenalty=10000
\clubpenalty=10000

\begin{figure*}[!t]
  \centering
  \includegraphics[width=0.97\textwidth]{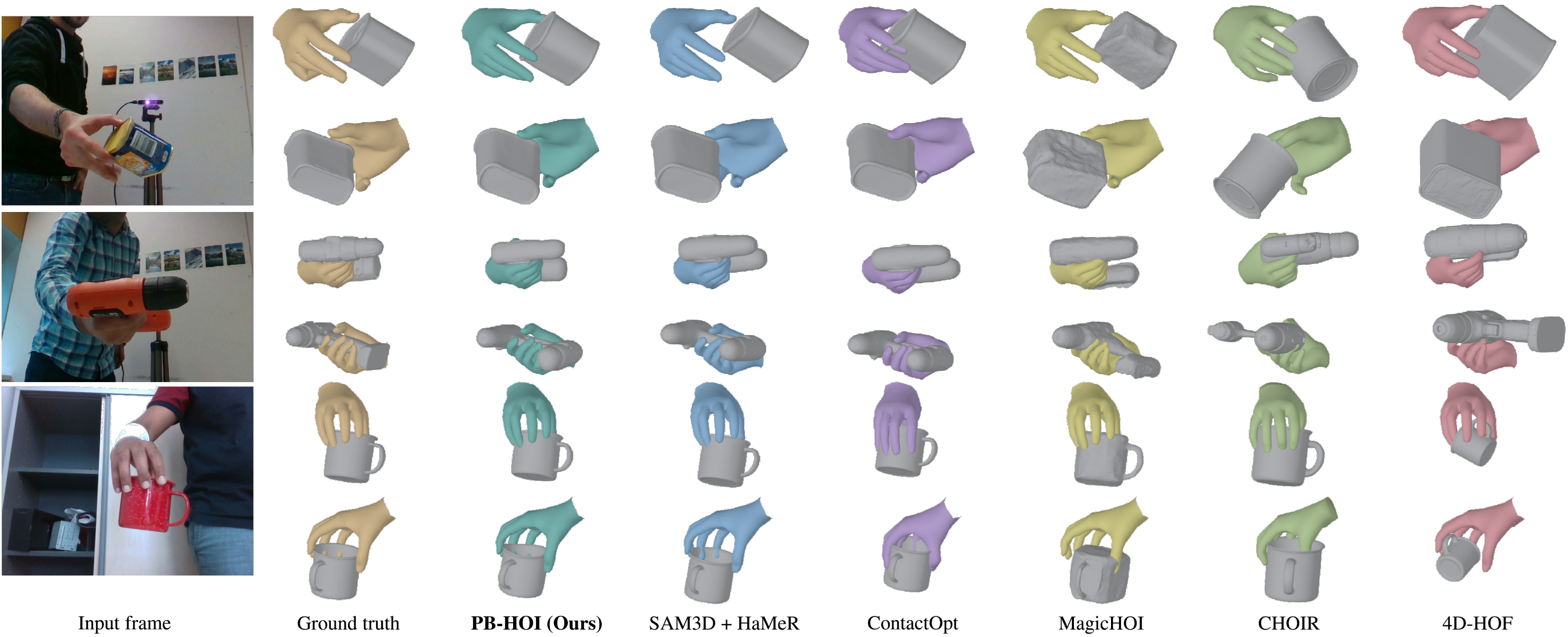}
  \caption{Qualitative comparison of rigid hand object reconstruction on HO3D-v3. Our method reduces interpenetration and gaps at hand–object contacts compared to the baselines.}
  \label{fig:ho3d_qualitative}
\end{figure*}

\begin{figure*}[!t]
  \centering
  \includegraphics[width=0.93\textwidth]{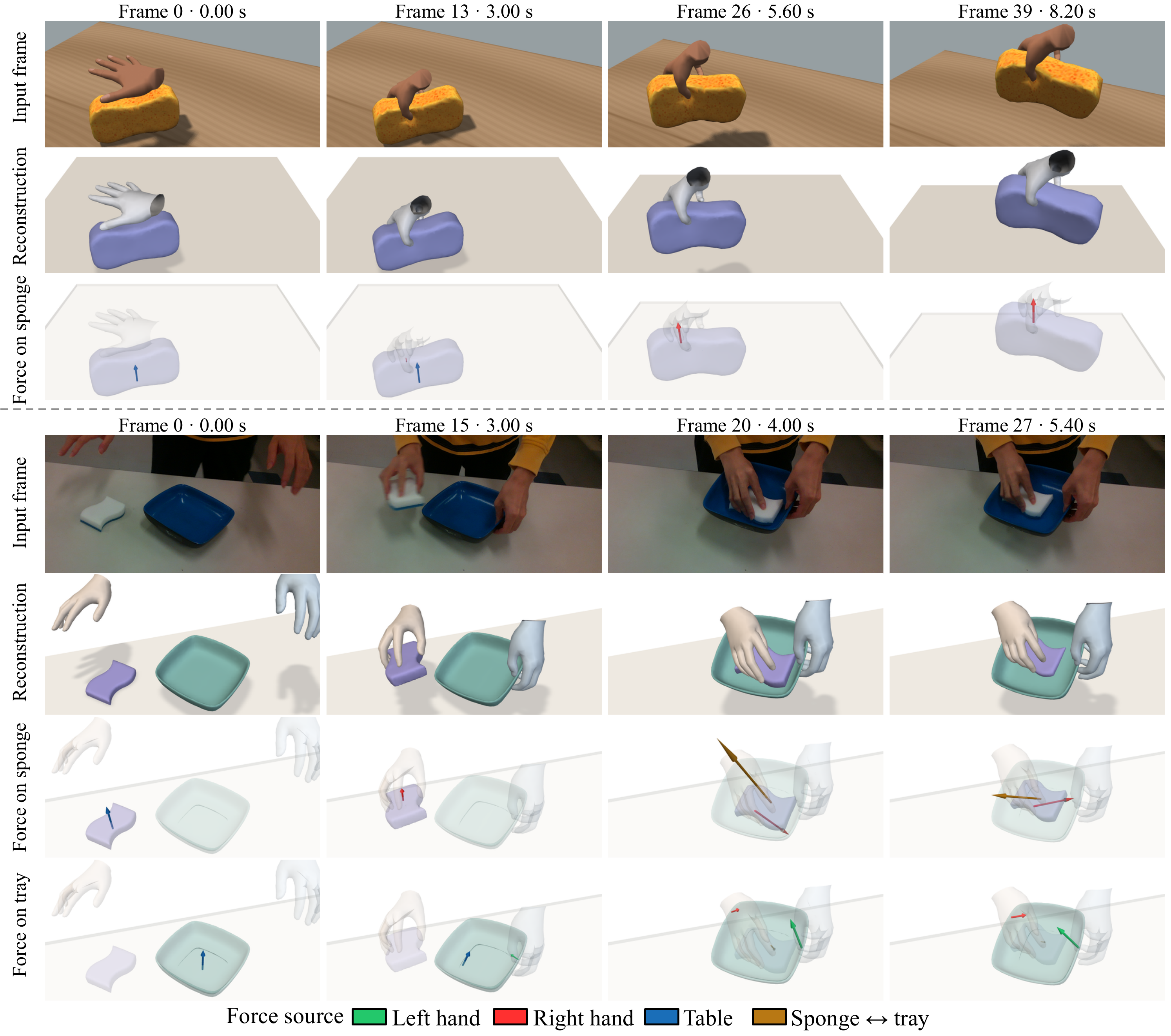}
  \caption{Deformable-object reconstruction from a simulated sponge sequence (top) and a real-world sequence (bottom). Each block shows the input frames with the reconstructed hands and objects. For each object, arrows show the total contact force from the environment (blue), another object (brown), or an individual hand (green, red). Arrow lengths represent force magnitudes normalized by the object’s weight.}
  \label{fig:deformable_qualitative}
  \vspace{-5px}
\end{figure*}

\begin{table*}[!t]
  \centering
  \footnotesize
  \renewcommand{\arraystretch}{1.2}
  \setlength{\tabcolsep}{2pt}
  \begin{tabular*}{\textwidth}{@{\extracolsep{\fill}}lccccccc@{}}
    \toprule
    & \multicolumn{2}{c}{Hand} & \multicolumn{3}{c}{Object} & \multicolumn{2}{c}{Interaction} \\
    \cmidrule(lr){2-3}\cmidrule(lr){4-6}\cmidrule(lr){7-8}
    Method & absMPJPE [mm] $\downarrow$ & MPJPE [mm] $\downarrow$ & CD [cm] $\downarrow$ & F5 [\%] $\uparrow$ & F10 [\%] $\uparrow$ & CD$_h$ [cm] $\downarrow$ & Pen. [mm] $\downarrow$ \\
    \midrule
    SAM3D + HaMeR (aligned) & 18.85 & 18.40 & 1.49 & 34.66 & 80.43 & 2.36 & 22.07 \\
    ContactOpt~\cite{grady2021contactopt} & 60.20 & 29.33 & 1.49 & 34.66 & 80.43 & 5.59 & 8.19 \\
    CHOIR~\cite{xu2026openchoir} & -- & 32.31 & 1.81 & 28.56 & 69.81 & 14.82 & 14.99 \\
    \textbf{PB-HOI (Ours)} & \textbf{11.72} & \textbf{12.41} & \textbf{1.26} & \textbf{42.17} & \textbf{85.82} & \textbf{1.92} & \textbf{1.73} \\
    \bottomrule
  \end{tabular*}
  \caption{Deformable reconstruction on ten simulated sequences. Best values are bold. SAM3D + HaMeR and ContactOpt give the same results on all three object metrics because both use the same fixed object shapes and poses.}
  \label{tab:deformable_results}
\end{table*}

\section{Experiments}
We compare PB-HOI with several baselines to test whether our physics-based optimization improves hand–object reconstruction for rigid and deformable objects. 
We ablate individual loss terms in our formulation. 
We also demonstrate how PB-HOI can refine existing HOI dataset annotations.

\subsection{Evaluation Setup}
\paragraph{Baselines.}
We compare against an aligned SAM~3D~\cite{sam3d2025} + HaMeR~\cite{pavlakos2024hamer} baseline, ContactOpt~\cite{grady2021contactopt}, MagicHOI~\cite{wang2025magichoi}, Open-CHOIR~\cite{xu2026openchoir} (CHOIR), and 4D-HOF~\cite{li2026fourdhof}.
The aligned baseline reconstructs the object mesh with SAM~3D, estimates hand poses with HaMeR, and registers and tracks the object with FoundationPose~\cite{wen2024foundationpose}.
We align each hand to the sensor depth by translating its wrist along the camera ray using the median difference between observed and rendered hand depth. To improve generation robustness, we resample an input frame and rerun SAM~3D if the registered mesh’s rendering loss exceeds a threshold.
ContactOpt takes the aligned SAM~3D + HaMeR result as initialization, and refines the initialized hand poses using predicted contact maps, while keeping the object mesh and trajectory fixed.
Our method starts from the same initialization and jointly optimizes hand poses, object geometry and poses, and contact forces.
MagicHOI, CHOIR and 4D-HOF use their own reconstruction pipeline without our initialization.
We run the released implementations of MagicHOI and CHOIR, report published results for 4D-HOF, and include both scores from our runs and published CHOIR scores.
The aligned baseline, ContactOpt and our method use RGB-D input. MagicHOI, CHOIR, and 4D-HOF use monocular RGB.

\paragraph{Datasets.}
We evaluate on HO3D-v3~\cite{hampali2021ho3dv3} following MagicHOI's evaluation protocol.
We obtain hand and object masks using SAM3~\cite{carion2025sam3segmentconcepts}.
Real-world datasets of deformable hand–object interactions with ground-truth annotations are rare because occlusion makes it difficult to accurately capture object deformation. We therefore evaluate our method on ten sequences simulated in SuperDex~\cite{superdex2026} with deformable objects from PokeFlex~\cite{obrist2025pokeflex}.
These sequences include one-handed and bimanual grasping, as well as squeezing, lifting, and rolling.
Each sequence contains 40 RGB-D frames with ground truth hand poses and the simulated deformed object mesh.

\paragraph{Metrics.}
Following MagicHOI~\cite{wang2025magichoi}, we evaluate all methods on hand pose, reconstructed object shape, and hand--object contact. We also introduce a new physics-based stability metric to evaluate whether the estimated contact can support the required object motion.

\begin{itemize}
\item \textbf{Hand Pose} We report wrist-relative mean per-joint position error (MPJPE, in millimeters) after centering the predicted and reference hands at their respective wrists.
For methods that use depth, we also report absolute MPJPE in camera coordinates to capture errors in both articulation and global hand placement.

\item \textbf{Object Shape}
We evaluate object shape using Chamfer distance (CD) and F-scores at 5 and 10\,mm (F5/F10).
Following MagicHOI, rigid-object shape is evaluated on the first scored frame after similarity ICP aligns the prediction to the reference by fitting rotation, translation, and uniform scale.

\item \textbf{Hand--Object Interaction}
CD$_h$ evaluates the object's position and shape relative to the hand.
Pen. reports the maximum hand--object penetration depth in each frame, averaged over frames.

\item \textbf{Physics Consistency}
To evaluate whether reconstructed contacts can support the object's motion, we introduce simulator stability (Stab.), the percentage of frames that remain stable under a virtual inertial load in MuJoCo~\cite{todorov2012mujoco}.
For each frame, we place the hand and object in their reconstructed poses at rest. From the reconstructed trajectory, we compute the net force and torque needed to produce the object’s motion and apply them in the opposite direction, i.e. inertial force. We then hold the hand fixed and simulate the object under gravity, contact forces, and these applied inertial forces and torques to test whether it remains stationary.

This tests whether the contacts can balance the acceleration required to produce the observed motion.
All methods use the same contact model, with zero contact margin. Collision geometry consists of convex decompositions of the reconstructed objects and the hand~\cite{wei2022coacd}.
A frame is considered as stable if the object's translation and rotation drift remain within 10\,mm and $10^{\circ}$, respectively, throughout a 0.2\,s rollout.
\end{itemize}

\subsection{Rigid Hand--Object Reconstruction}
Table~\ref{tab:ho3d_baselines} shows that our method improves over the baselines in rigid hand--object reconstruction.
Absolute MPJPE decreases by 12.51\,mm, and CD$_h$ decreases from 2.07 to 0.98\,cm, which suggests that our method achieves better global and local alignment than the initialization.
Wrist-relative MPJPE remains close to the strong HaMeR initialization, differing by only 0.02\,mm.
In terms of object estimation, our geometry refinement improves the SAM~3D initialization, reducing object CD by 0.18\,cm and improving F5 and F10 scores.
Considering hand object interaction and physics feasibility, our method achieves the lowest penetration and highest simulator stability of 67.98\%, supporting the effectiveness of our physics-based optimization.
ContactOpt achieves the second-best stability at 45.46\%, but its estimated hand deviates further from the reference hand pose.
As shown in Figure~\ref{fig:ho3d_qualitative}, qualitatively our method produces the most physically stable grasps without large penetration and floating.

\subsection{Deformable Hand--Object Reconstruction}
Table~\ref{tab:deformable_results} compares our method to ContactOpt, and CHOIR on simulated deformable sequences.
Object shape metrics compare each frame with its deformed reference mesh using the same shape-alignment procedure as Table~\ref{tab:ho3d_baselines}.
For deformable hand object reconstruction, PhysTwin~\cite{jiang2025phystwin} is the closest open-source baseline we identified.
However, its reconstruction pipeline initializes hand--object spring connections in the first frame and retains them throughout reconstruction.
Our task instead requires recovering contacts that form, slide, and release, which causes PhysTwin to fail. Therefore we do not provide a comparison in Table~\ref{tab:deformable_results}.

Compared with the baselines, our method achieves the lowest object CD of 1.26\,cm and the highest F5 and F10 scores, showing that it captures object deformation accurately.
Joint optimization also improves the HaMeR initialization, reducing wrist-relative MPJPE by 5.99\,mm.
Our method achieves the lowest penetration of 1.73\,mm, compared with more than 8\,mm for all baselines.
ContactOpt reduces penetration compared with the SAM~3D+HaMeR initialization, but its estimated hand again deviates further from the reference pose.

Qualitatively, Figure~\ref{fig:deformable_qualitative} illustrates our estimated hand poses, object deformation, and contact forces in both simulated and real-world captured sequences.
The real example further demonstrates interactions involving two hands, a rigid tray, and a deformable sponge, including contact between the objects.

\subsection{Ablation Study}
We remove rendering, penetration, or contact loss separately from the rigid joint optimizer, keeping the initialization, and remaining settings fixed (Table~\ref{tab:ho3d_baselines}).
The render ablation removes both mask and depth losses, the penetration ablation removes the penetration loss, and the contact ablation removes complementarity and friction-cone penalties. Without rendering, absolute MPJPE rises from 6.17 to 22.17\,mm and CD$_h$ from 0.98 to 2.22\,cm, showing that mask and depth evidence provide better global and local interaction alignment in space.
Without penetration loss, the mean per-frame maximum penetration increases by 2.88\,mm, despite similar joint error.
Without contact loss, our method achieves similar MPJPE and slightly better penetration, but simulator stability drops by 23.36\%.
This drop indicates that joint accuracy and low penetration alone are insufficient to physically support the observed motion.
This ablation study demonstrates that visual, geometric, and physics jointly improve hand object estimation.

\begin{figure}[!t]
  \centering
  \begingroup
  \color{black}
  \footnotesize
  \setlength{\tabcolsep}{0pt}
  \setlength{\arrayrulewidth}{0.5pt}
  \arrayrulecolor{black}
  \renewcommand{\arraystretch}{0}
  \def\DexYCBPairGap{1pt}
  \def\DexYCBRuleGap{2pt}
  \edef\DexYCBPanelWidth{\the\dimexpr(\linewidth-\DexYCBPairGap-\DexYCBPairGap-\DexYCBRuleGap-\DexYCBRuleGap-\arrayrulewidth)/4\relax}
  \begin{tabular}{@{}c@{\hspace{\DexYCBPairGap}}c@{\hspace{\DexYCBRuleGap}}|@{\hspace{\DexYCBRuleGap}}c@{\hspace{\DexYCBPairGap}}c@{}}
  \multicolumn{2}{@{}c@{\hspace{\DexYCBRuleGap}}}{Penetration} &
  \multicolumn{2}{@{\hspace{\DexYCBRuleGap}}c@{}}{Floating} \\[4pt]

  \includegraphics[width=\DexYCBPanelWidth]{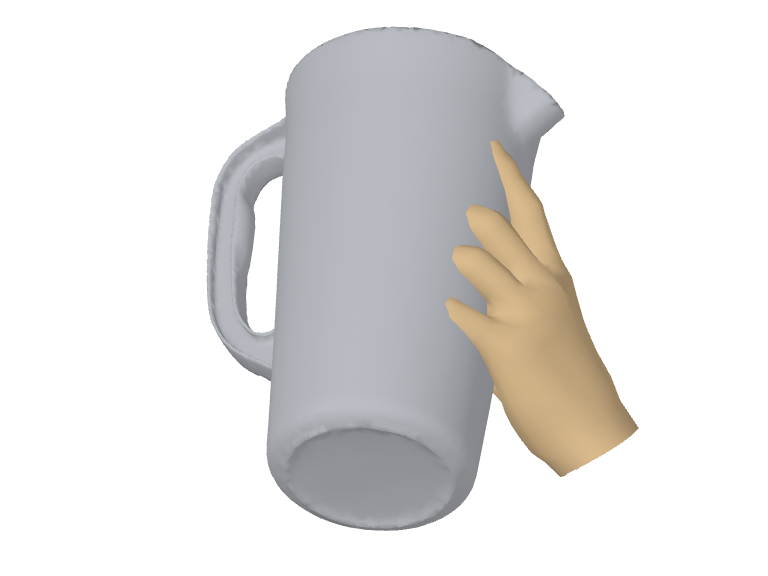} &
  \includegraphics[width=\DexYCBPanelWidth]{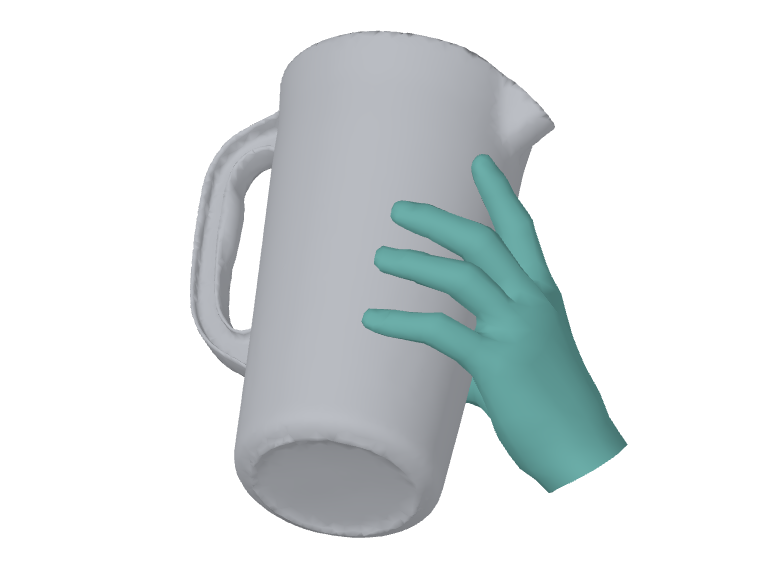} &
  \includegraphics[width=\DexYCBPanelWidth]{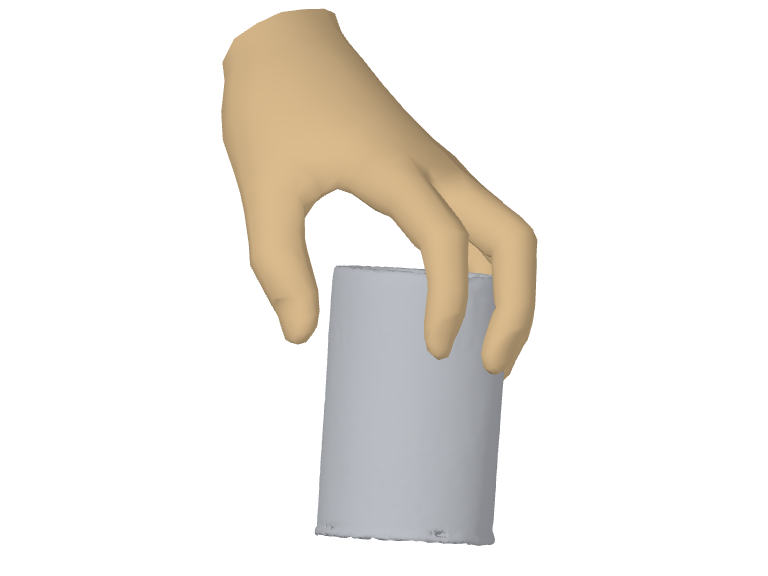} &
  \includegraphics[width=\DexYCBPanelWidth]{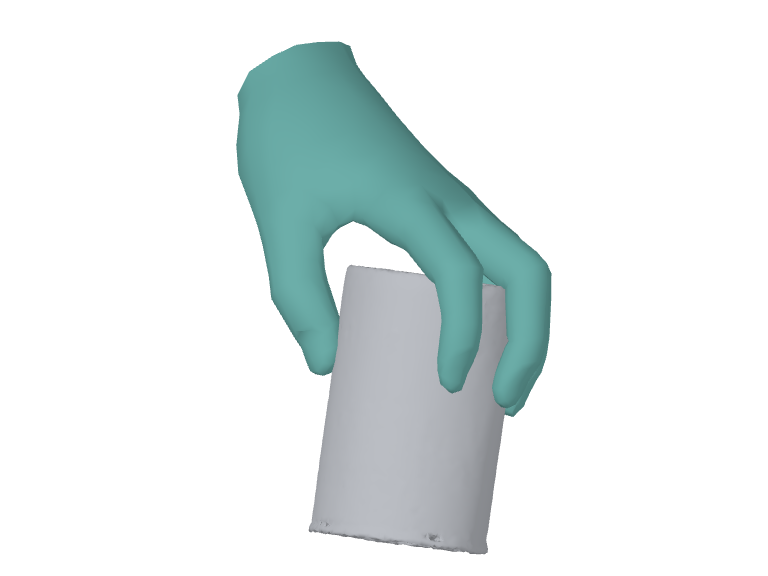} \\[0pt]

  \includegraphics[width=\DexYCBPanelWidth]{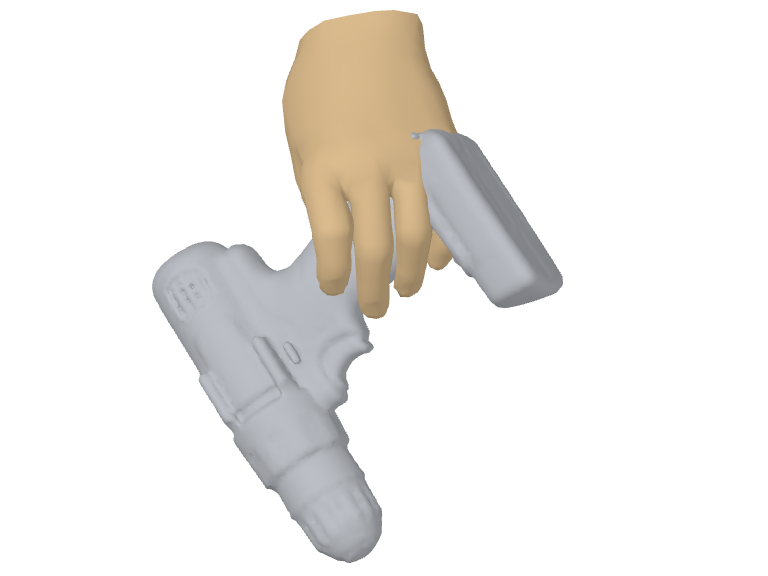} &
  \includegraphics[width=\DexYCBPanelWidth]{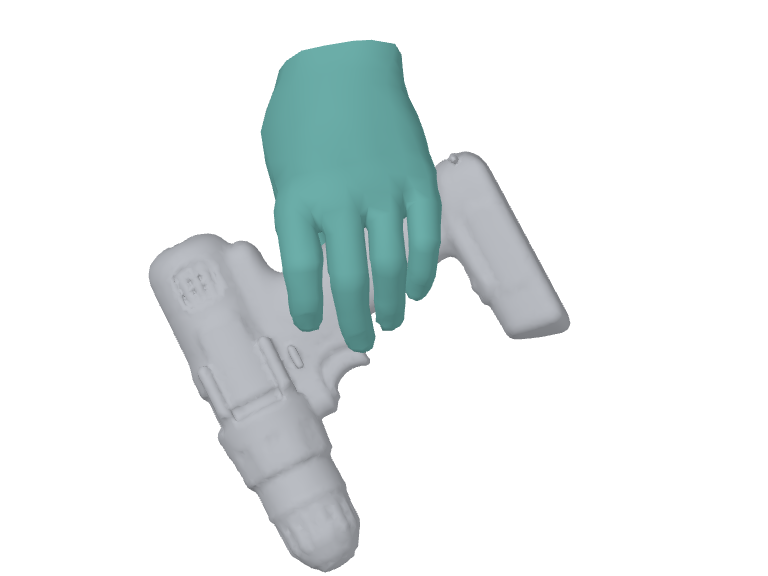} &
  \includegraphics[width=\DexYCBPanelWidth]{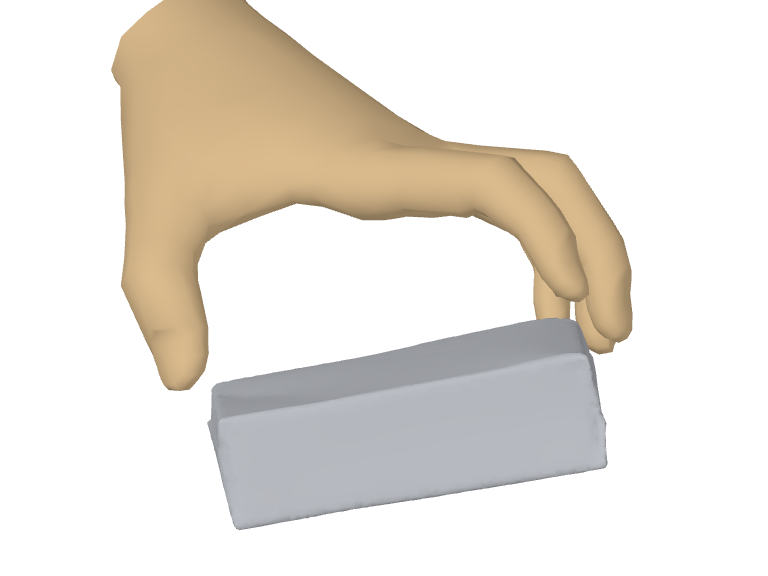} &
  \includegraphics[width=\DexYCBPanelWidth]{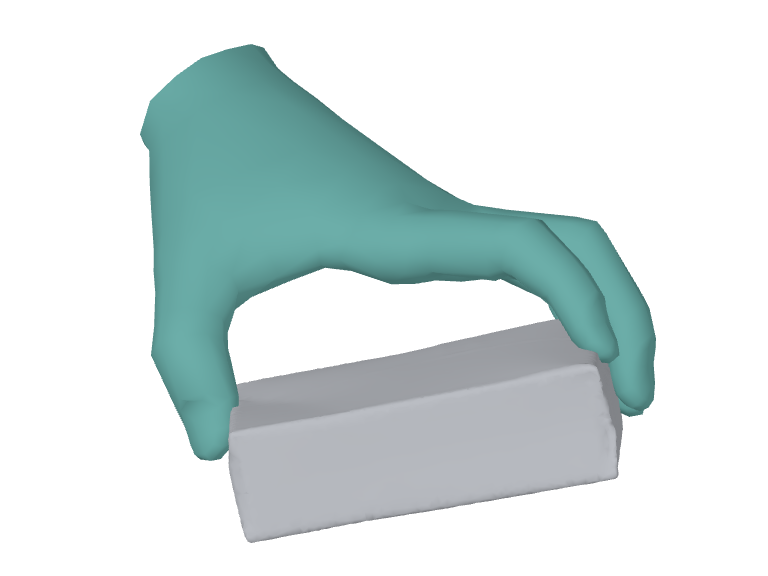} \\[0pt]

  \includegraphics[width=\DexYCBPanelWidth]{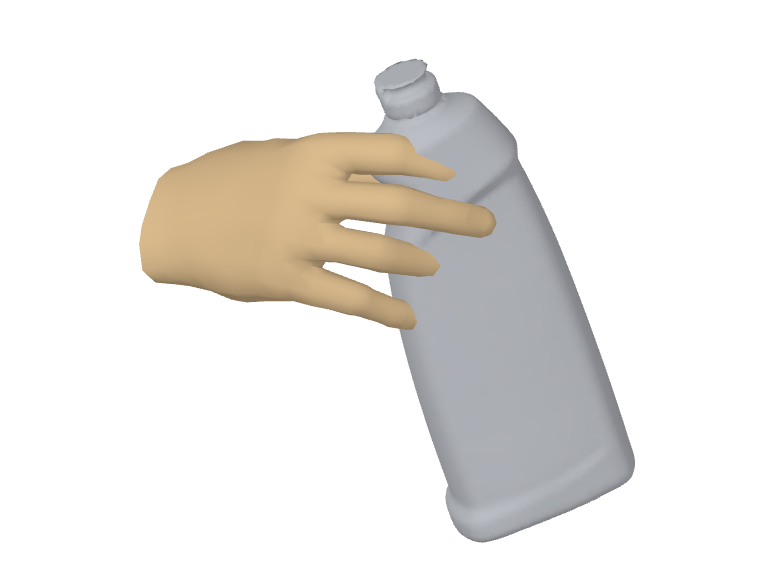} &
  \includegraphics[width=\DexYCBPanelWidth]{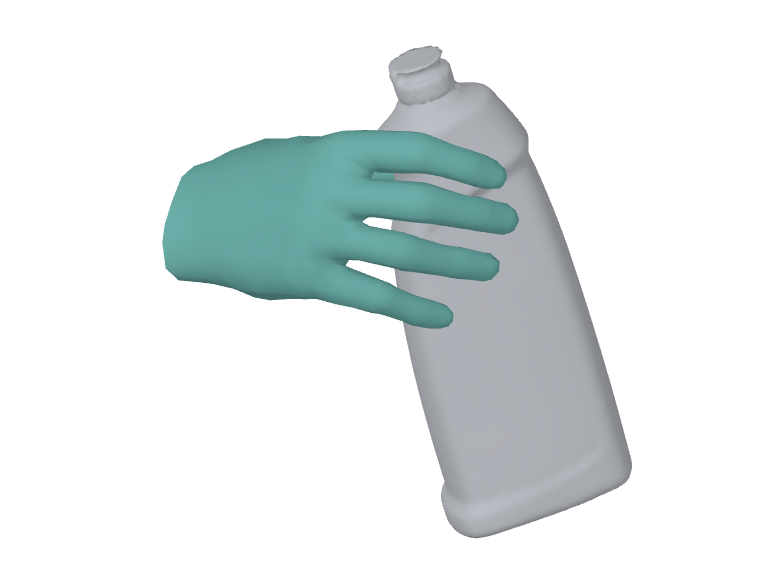} &
  \includegraphics[width=\DexYCBPanelWidth]{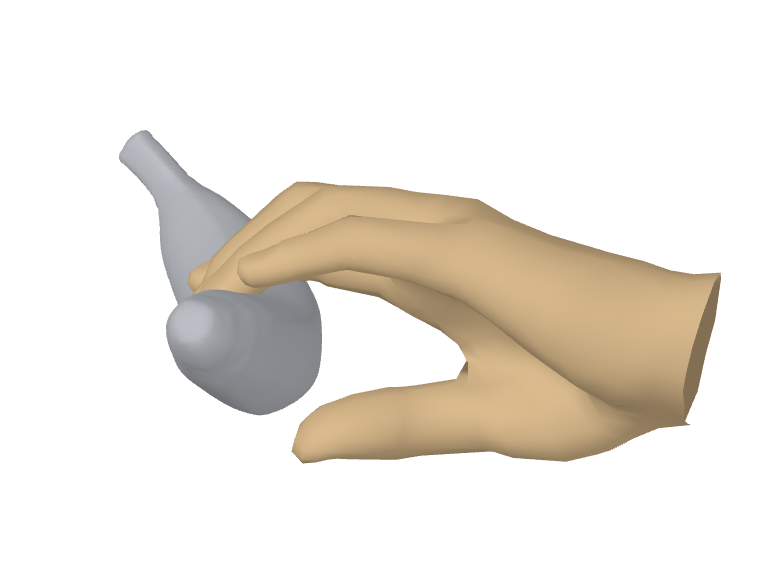} &
  \includegraphics[width=\DexYCBPanelWidth]{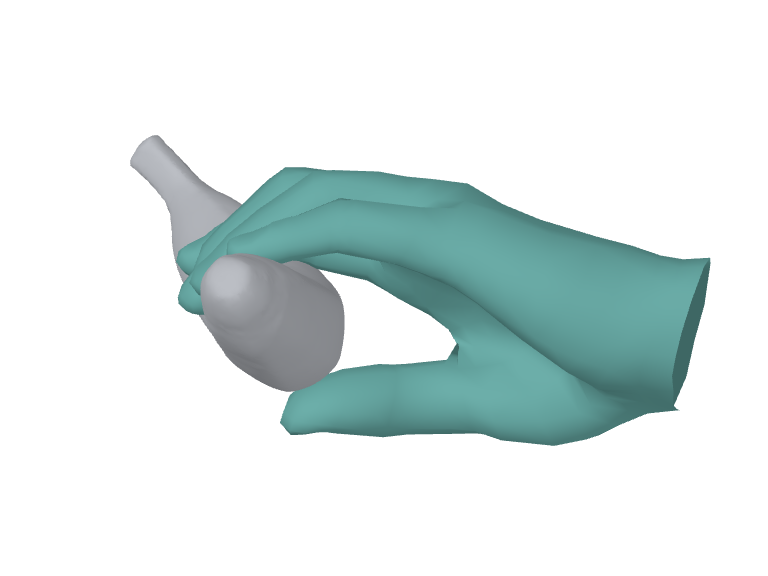} \\[0pt]

  \includegraphics[width=\DexYCBPanelWidth]{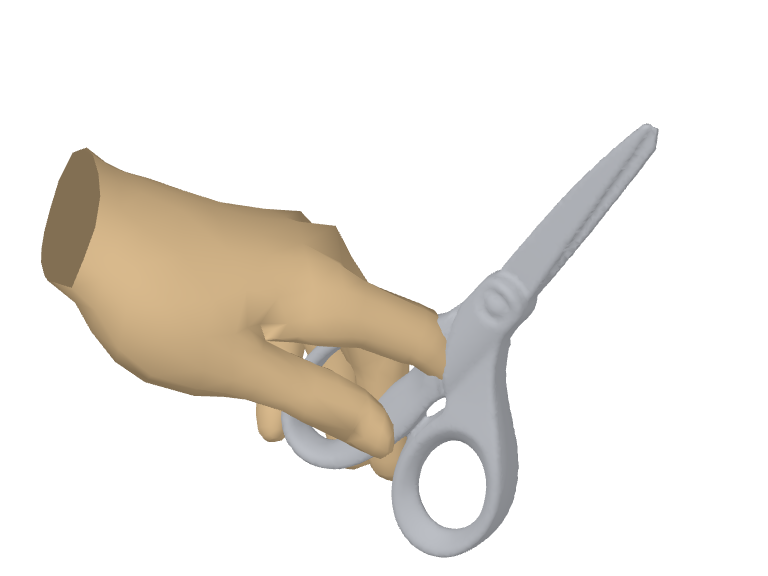} &
  \includegraphics[width=\DexYCBPanelWidth]{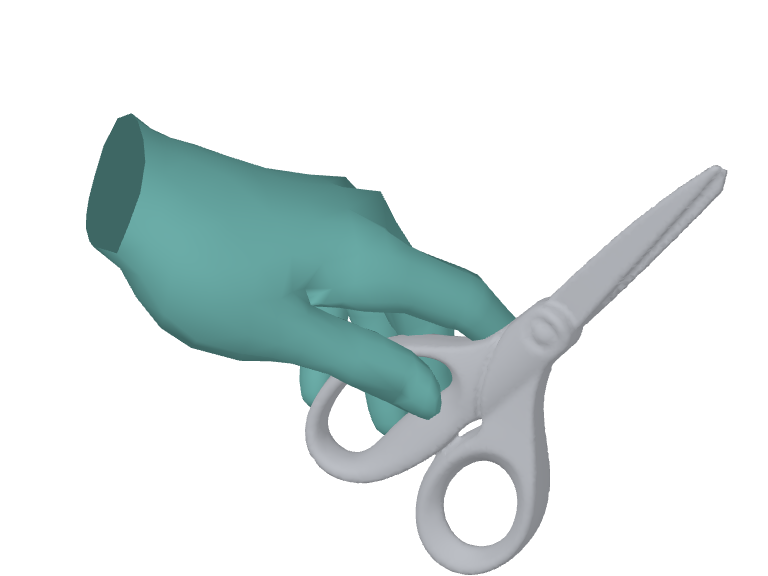} &
  \includegraphics[width=\DexYCBPanelWidth]{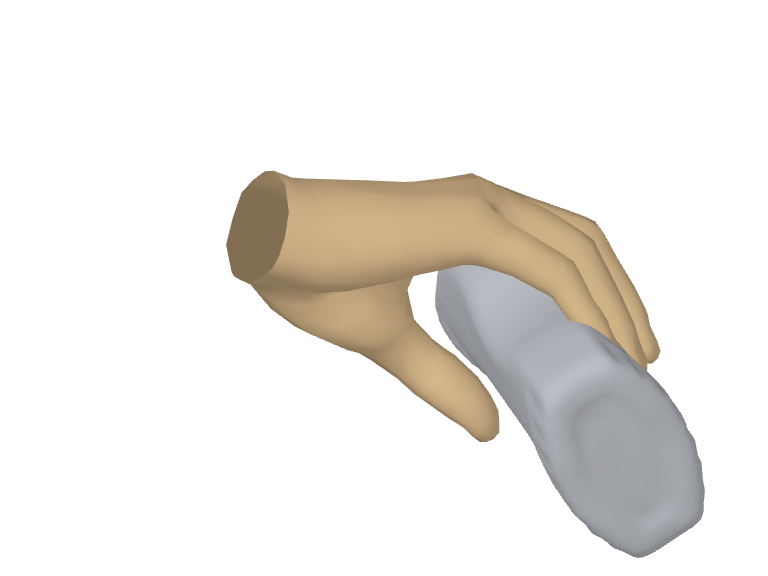} &
  \includegraphics[width=\DexYCBPanelWidth]{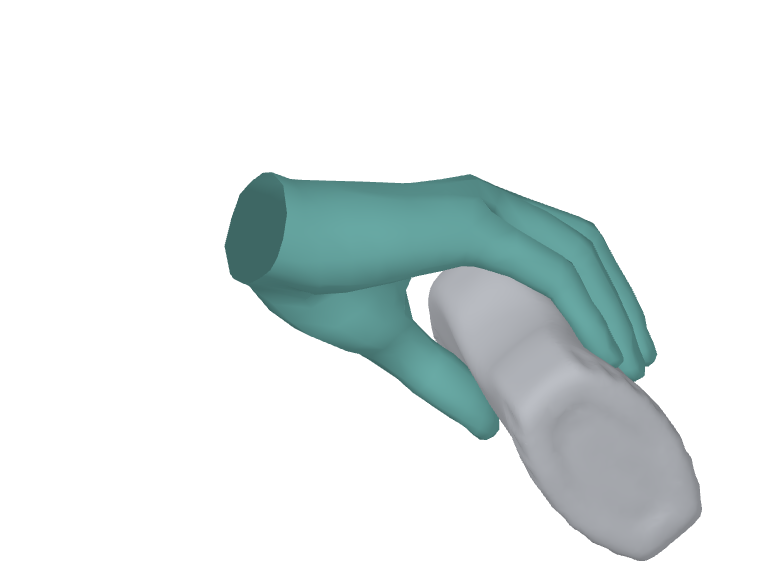} \\[0pt]

  \includegraphics[width=\DexYCBPanelWidth]{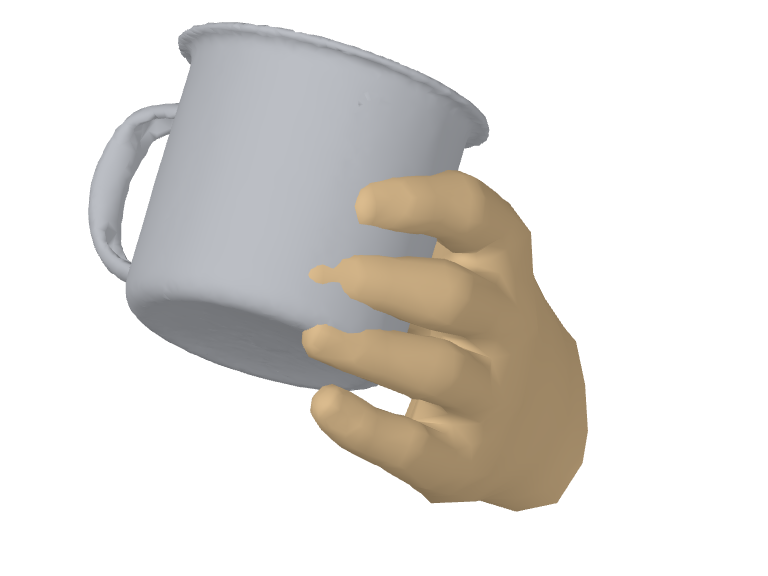} &
  \includegraphics[width=\DexYCBPanelWidth]{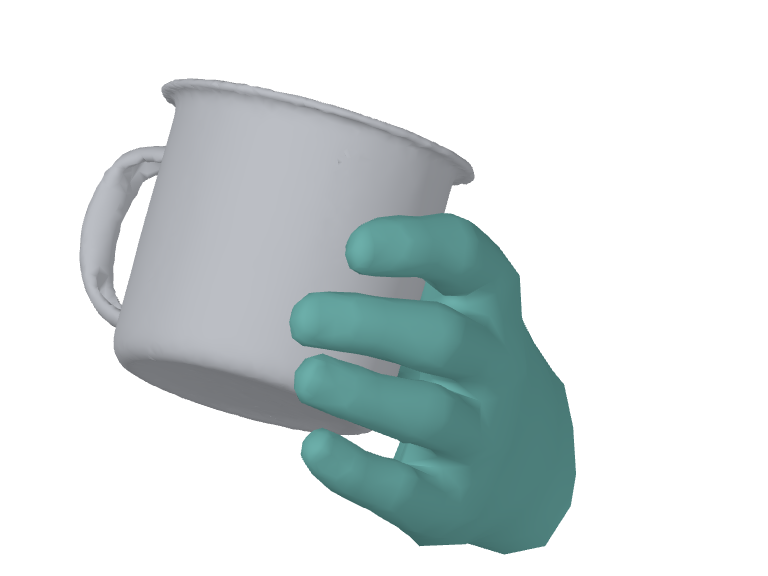} &
  \includegraphics[width=\DexYCBPanelWidth]{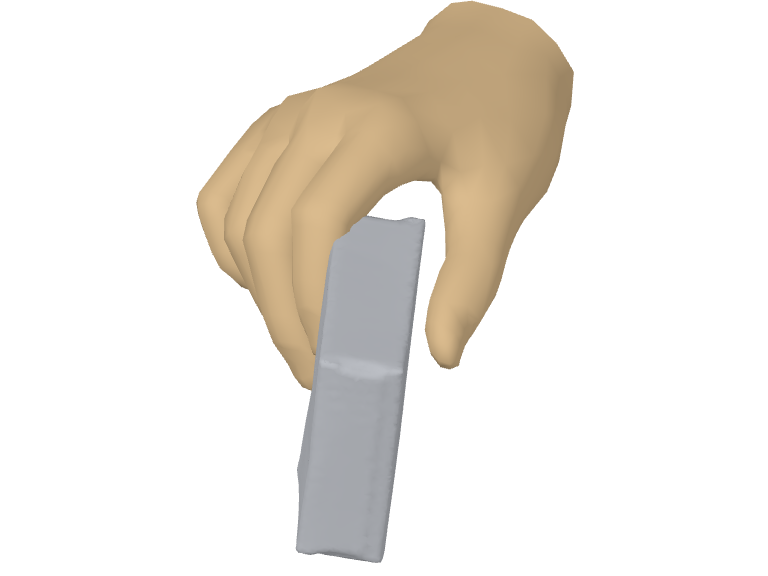} &
  \includegraphics[width=\DexYCBPanelWidth]{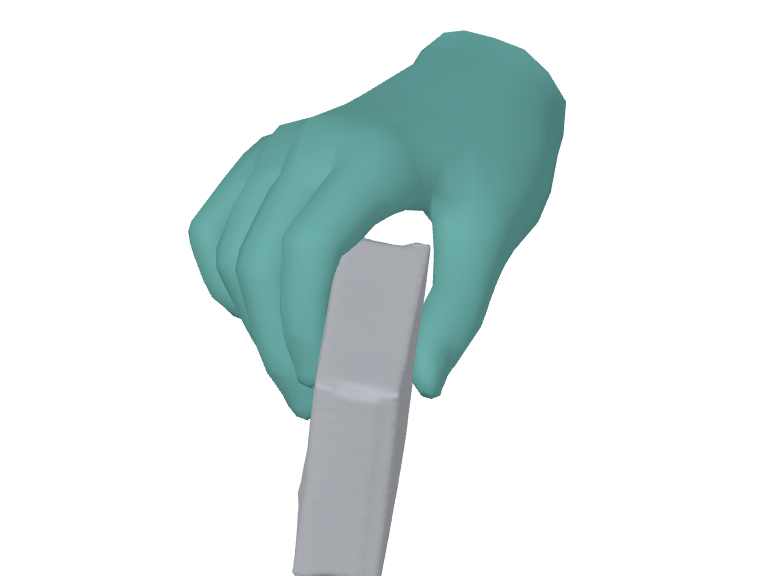} \\[0pt]

  Annotated GT & Ours & Annotated GT & Ours \\
\end{tabular}
  \endgroup
  \vspace{-5 pt}
  \caption{Refining DexYCB annotations. Penetration examples (left) and floating examples (right) compare the released annotations with our refinement.}
  \label{fig:dexycb_qualitative}
  \vspace{-5 pt}
\end{figure}

\subsection{Refining Existing HOI Annotations}
HOI datasets, like DexYCB~\cite{chao2021dexycb}, provide synchronized RGB-D observations from eight cameras, subject-specific MANO shapes, and known YCB object models.
Its annotation procedure fits poses using multiview depth, manually labeled image keypoints, and hand-pose regularization.
It does not explicitly enforce force and moment balance, motivating an annotation-refinement experiment with PB-HOI.
For this experiment, we initialize from the released poses and refine hand and object trajectories together with contact forces. 
Our method reduces deep penetration and floating artifacts in the original ground truth annotations in Figure~\ref{fig:dexycb_qualitative}.

\endgroup

\section{Conclusion}

This paper demonstrates that physics-based optimization improves the plausibility of hand-object interaction 3D reconstructions compared to vision-based tracking alone. Our approach enforces consistency of hand motions with the physics of rigid and deformable objects, resolves penetration and floating artifacts, and infers force and contact distributions. The approach demonstrates improved transferability to simulation compared to state-of-the-art, and it also shows promise in annotating hand-object interaction video datasets, resolving several artifacts found in the DexYCB dataset's ground truth annotations. 
In future work, our method can be used to train vision-based reconstruction models using annotations of pose, contact, and force. We also plan to explore the application of our method to train dexterous robotic manipulation skills. 


\section*{Acknowledgments}
This work was supported in part by NSF under Grant \#2409661.

{
    \small
    \bibliographystyle{ieeenat_fullname}
    \bibliography{main}
}


\end{document}